\documentclass[letterpaper]{article} 
\usepackage{aaai2027}  
\usepackage[hyphens]{url}  
\usepackage{graphicx} 
\usepackage{natbib}  
\usepackage{caption} 
\usepackage{amsmath}
\usepackage{amsthm}
\usepackage{multirow}
\usepackage{caption} 
\usepackage{subcaption}
\nocopyright
\usepackage{algorithm}
\usepackage{algorithmic}
\DeclareCaptionStyle{ruled}{labelfont=normalfont,labelsep=colon,strut=off}

\newtheorem{definition}{Definition}
\usepackage{booktabs}

\title{NeuralSkeleton: Generative Skeleton Prediction for Heuristic Rectilinear Steiner Minimum Arborescence Construction}

\author{
    Zhiping Jin\textsuperscript{\rm 1},
    Biao Liu\textsuperscript{\rm 1},
    Qi Xu\textsuperscript{\rm 2},
    Xingquan Li\textsuperscript{\rm 3},
    Bo Yuan\textsuperscript{\rm 1}\corresponding
}

\affiliations{
    \textsuperscript{\rm 1}Department of Computer Science and Engineering, Southern University of Science and Technology, Shenzhen, China\\
    \textsuperscript{\rm 2}School of Microelectronics, University of Science and Technology of China, Hefei, China\\
    \textsuperscript{\rm 3}School of Integrated Circuits, Southeast University, Nanjing, China\\
    \{jinzp2024, liub2024\}@mail.sustech.edu.cn,
    xuqi@ustc.edu.cn,
    x.li@seu.edu.cn,
    yuanb@sustech.edu.cn
}

\begin{document}

\maketitle

\begin{abstract}
The construction of Rectilinear Steiner Minimum Arborescence (RSMA) is critical in modern chip design flow. Exact RSMA methods suffer from prohibitive runtime, while heuristic RSMA methods are prone to falling into local optima. This paper proposes NeuralSkeleton, a learning-based RSMA construction method. Specifically, the RSMA skeleton is represented as a connection heatmap, and a generative model is trained to predict the heatmap given pin nets as inputs. Routing anchors are then extracted from the predicted heatmap using a routing skeleton decoding algorithm, and finally, the RSMA is constructed through a heuristic refinement process. Extensive experiments demonstrate that NeuralSkeleton significantly outperforms the well-known heuristic algorithm in terms of total wirelength, achieving an average gap of only 0.35\% from the optimal solutions. Additionally, NeuralSkeleton exhibits strong generalization to both large-scale pin nets and real-world benchmarks.
\end{abstract} 

\begin{links}
    \link{Code}{https://github.com/JZP1112/NeuralSkeleton}
\end{links}

\section{Introduction}

The Rectilinear Steiner Minimum Tree (RSMT) is a fundamental problem in Electronic Design Automation (EDA) for Very Large Scale Integration (VLSI) design \cite{lin:3d-hanan-rsmt}. The objective of RSMT is to construct a tree with minimum total edge length in Manhattan distance to connect a given set of nodes, possibly through additional nodes called Steiner nodes \cite{chu:flute}. It has been proven that RSMT is NP-complete \cite{garey:rst-np-complete}.

With the scaling of VLSI technology, interconnect delay has become a critical concern in the design of complex and high-performance circuits \cite{bartoschek:repeater-tree,boese:elmore-steiner,wu:delay-driven-rst}. While RSMT aims to minimize total edge length, this optimization often results in longer path lengths between the source and certain sinks, ultimately increasing path delay. To address this issue, the Rectilinear Steiner Minimum Arborescence (RSMA) was formulated \cite{nastansky:cost-minimal}, enforcing that the path length from the source to each sink equals their pairwise Manhattan distance. RSMA guarantees the minimal source-to-sink path length and outperforms traditional Steiner trees, potentially reducing interconnect delay by up to 66\% \cite{cong:performance-driven,lim:performance-oriented-rst}. The RSMA problem is NP-complete \cite{rsanp}.

\begin{figure}[t]
    \centering
    \includegraphics[width=\linewidth]{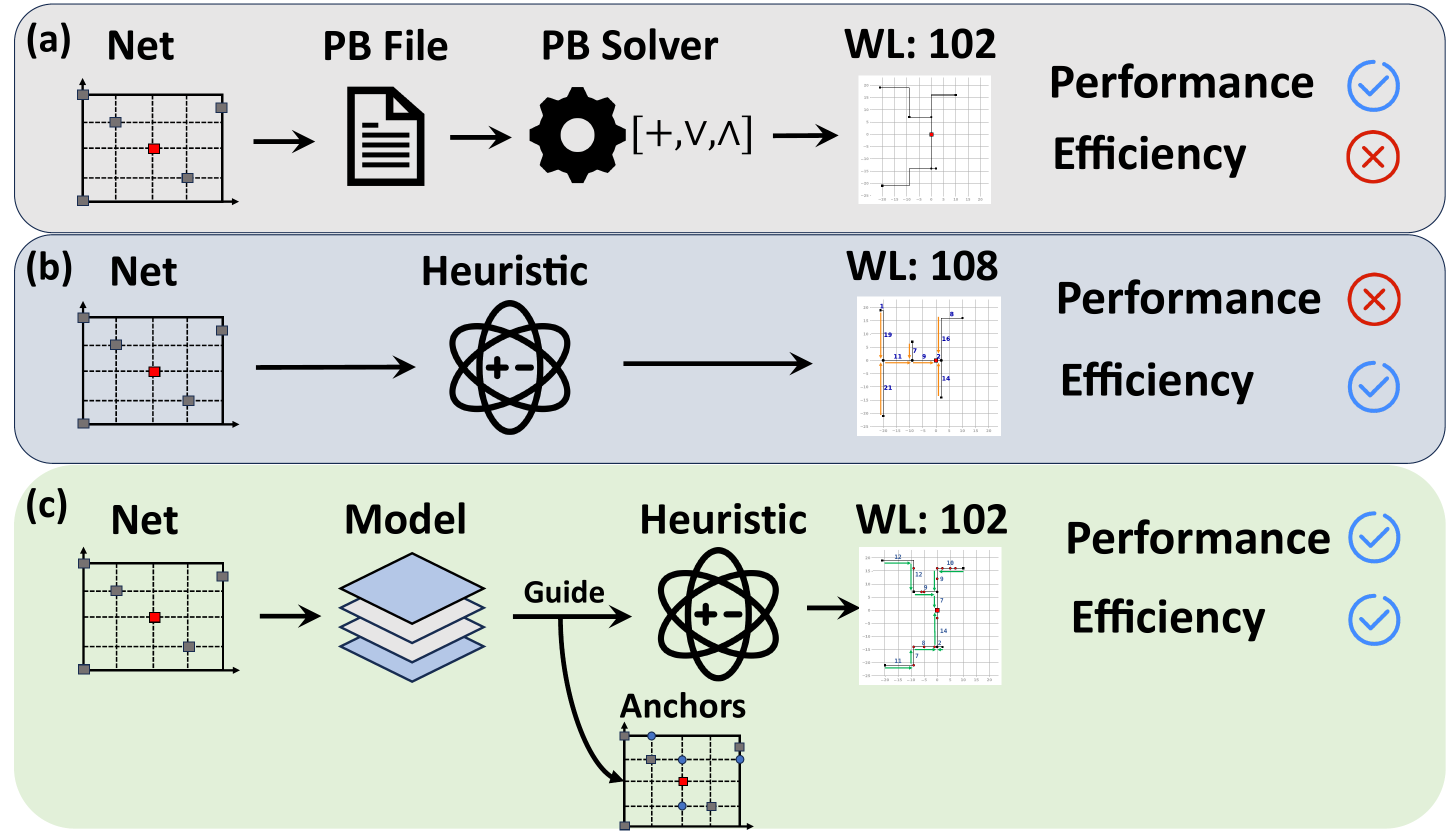}
    \caption{Workflow comparison of RSMA construction paradigms. (a) The exact algorithm ensures optimality but lacks efficiency. (b) The heuristic approach is fast but yields suboptimal wirelength. (c) Our method predicts routing anchors via a generative model to guide the heuristic, achieving both optimal performance and high efficiency.}
    \label{fig:motivation}
\end{figure}

To construct RSMA, several optimal algorithms have been proposed, such as the integer programming method \cite{nastansky:cost-minimal}, and the dynamic programming method \cite{cong:efficient-rsa}. Recently, through formulating the construction of RSMA as a Pseudo-Boolean problem, the RoundingSat solver \cite{jan:roundingsat}-based method is proposed \cite{wang:pseudo-boolean-rsa}. However, as illustrated in Fig. \ref{fig:motivation} (a), their scalability is limited due to the prohibitive runtime as the number of pins increases. To address this, various heuristics \cite{cordova:heuristic-rsa,pan:topology-design,alexander:fpga-routing,ramnath:rsa-approximations,julstrom:chc} have been developed to obtain near-optimal solutions. Among them, the CL algorithm \cite{cordova:heuristic-rsa} is the most representative heuristic \cite{chen:salt,yang:towards-timing-driven,leung:fast-optimal-rsa,lau:oasalt}. However, as shown in Fig. \ref{fig:motivation} (b), the heuristics often construct RSMA solutions far from the optima due to their greedy nature, which provides an upper bound at most twice the optimal solution. A closely related routing problem is the Shallow-Light Tree (SLT), which can be viewed as a trade-off between RSMT and RSMA. It seeks to minimize wirelength while bounding the source-to-sink path lengths. Representative SLT methods include SALT \cite{chen:salt} and YSD \cite{yang:towards-timing-driven}. However, because SLT explicitly trades off wirelength and path delay, existing SLT methods often yield suboptimal solutions when applied to RSMA problems.

Although no machine learning method specifically targets the RSMA problem, learning-based approaches have already been successfully applied to other Steiner tree problems, which are superior to expert-designed heuristics. For example, by formulating the Steiner tree problem as a sequential decision-making process, reinforcement learning (RL) enables the agent to learn a policy that effectively constructs high-quality Steiner trees \cite{liu:rest,yang:towards-timing-driven,lin:unified-drl-smt,du2025OAREST,lin:obstacle-avoiding-smt,chen:oarsmt-mcts,gosteiner}. Besides, different supervised learning (SL) paradigms have also been explored. GAT-Steiner \cite{onal:gat-steiner} utilizes graph attention network to predict Steiner nodes, and NN-Steiner \cite{kahng:nn-steiner} integrates neural network components into a classical PTAS \cite{arora:ptas-tsp} framework to predict Steiner configurations. Moreover, generative models have emerged as a promising direction, demonstrating a strong ability to capture globally optimized routing structures \cite{ut:lbr,cheng:policy-gradient}. HubRouter \cite{du:hubrouter} can be regarded as the first generative method for RSMT construction by transferring the pin-pin connection problem to a hub-pin connection problem. DSBRouter \cite{shi:dsbrouter}, on the other hand, represents the first end-to-end RSMT construction method grounded in the Diffusion Schr\"odinger Bridge model \cite{shi:dsb} for direct topology generation.

Since RSMA requires strict equality constraints, i.e., the source-to-sink path length must equal the pairwise Manhattan distance, it is challenging to be solved directly using learning-based methods. On the other hand, heuristics are good at satisfying hard constraints during the step-by-step construction process. Therefore, by combining the global prediction capabilities of learning-based methods with the local construction strengths of heuristic methods, we propose \textbf{NeuralSkeleton}, a two-stage RSMA algorithm: $i)$ \textbf{Connection Heatmap Prediction}: leveraging a neural network to predict a dense connection heatmap that captures the optimal routing structure; and $ii)$ \textbf{Routing Anchor Extraction}: extracting high-confidence routing anchors from the predicted heatmap to guide the CL heuristic \cite{cordova:heuristic-rsa} in a ``predict-then-refine'' manner, as depicted in Fig. \ref{fig:motivation} (c). The main contributions of this work are summarized as follows:
\begin{itemize}
  \item A dense connection heatmap representation is introduced to model RSMA skeletons, reformulating the RSMA construction problem as a generative prediction task that captures global structural priors while adhering to strict Manhattan distance equality constraints.
  \item A heatmap-based routing skeleton decoding (HRSD) algorithm is deployed to bridge the gap between continuous probabilistic heatmaps and discrete routing topologies, guiding heuristic decisions toward the global optima.
  \item Extensive experimental results demonstrate that NeuralSkeleton significantly outperforms both classical heuristics and state-of-the-art learning-based frameworks in wirelength optimization while maintaining exceptional scalability. Furthermore, our method exhibits strong generalization to unseen large-scale instances and robust applicability on real-world industrial benchmarks.
\end{itemize}

\begin{figure*}[t]   
  \centering
  \includegraphics[width=\linewidth]{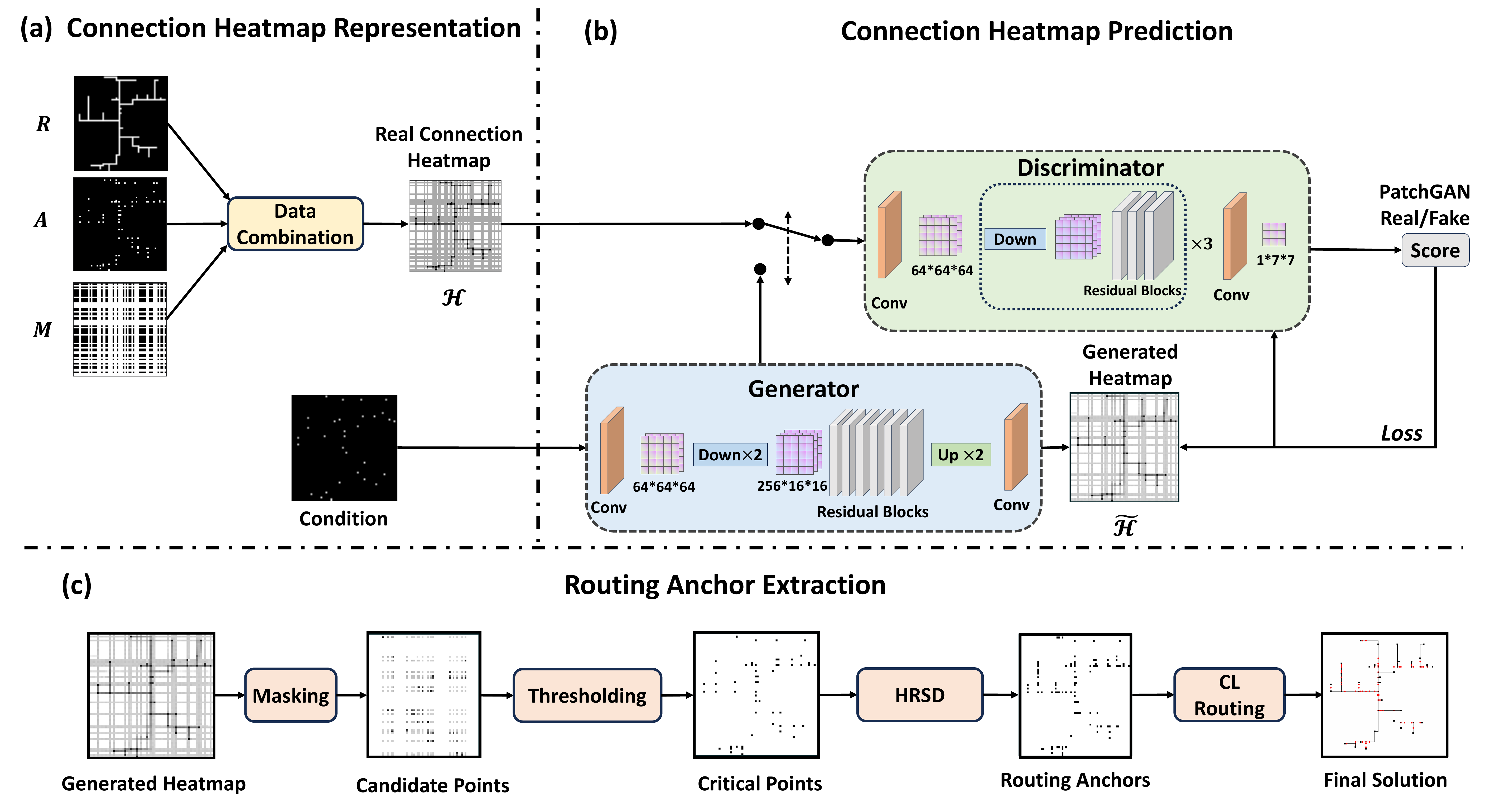}
  \caption{NeuralSkeleton framework. (a) Connection heatmaps, composed of three components, represent the skeleton of RSMAs. (b) During the first stage, NeuralSkeleton predicts the connection heatmaps from the condition images. (c) During the second stage, NeuralSkeleton extracts the routing anchors from the predicted heatmaps and generates final RSMAs.}
  \label{fig:pipeline}
\end{figure*}

\section{Preliminary}

\subsection{RSMA Definition}

Given a set of points (i.e., pins in VLSI) \( P = \{r, v_1, v_2, ..., v_n\} \), where \( r \) is the source and \( \{v_1, v_2, ..., v_n\} \) are the sinks, RSMA aims to construct a directed tree \( T = (V, E) \) rooted at \( r \) that spans all sinks. To minimize the time delay in VLSI design, \( T \) must strictly follow the shortest path constraint: the path length \( d_T(r, v) \) from the source \( r \) to each sink \( v \) must equal their Manhattan distance, which is formulated as:
\begin{equation}
    d_T(r, v) = d_M(r, v),\ \forall v \in P \setminus \{r\},
\end{equation}
where \( d_M(u, v) = |x_u - x_v| + |y_u - y_v| \) denotes the $\mathcal{L}_1$ distance (Manhattan distance) between two points \( u \) and \( v \) in the 2D plane. RSMA seeks to minimize the total wirelength \( w(T) \) under the above constraint \cite{rao:rsa-original}.

\subsection{The CL Heuristic}
\label{sec:cl}
The CL algorithm \cite{cordova:heuristic-rsa} is a well-known heuristic for RSMA construction. According to the detailed formulation and implementation provided in recent literature \cite{chen:salt,leung:fast-optimal-rsa,yang:towards-timing-driven}, CL transforms all pins into a polar coordinate system rooted at the source, differing from other RSMA methods that operate in a Cartesian system. The RSMA is constructed by iteratively merging sink points and intermediate Steiner points based on a specific greedy strategy. Specifically, there is a priority queue of candidate points, where priority is defined by both geometry and direction, assigning higher priority to points with larger Manhattan distances from the source and larger polar angles. In each iteration of CL, the highest-priority candidate is popped and then merged with its angular neighbors to ensure strict satisfaction of the RSMA shortest-path constraints at every step.

While the greedy strategy of CL guarantees the legality of RSMA solutions, the final topology is heavily dependent on the initial set of candidate points. In CL, only sinks are regarded as initial candidates. Given limited candidate points, the construction of RSMA topology can only be performed with coarse granularity. CL algorithm tends to generate relatively long paths. To overcome this limitation, we propose to enrich the initial candidate set with additional anchor points that are expected to be located on the skeleton of the optimal RSMA topology. In NeuralSkeleton, the anchors are extracted from a connection heatmap which is predicted by a generative model. These points guide RSMA topology construction in a more fine-grained manner to achieve a superior global topology with reduced total wirelength.

\section{Method}

The overall framework of NeuralSkeleton is illustrated in Fig.~\ref{fig:pipeline}. As a generative approach, we first design an RSMA-specific connection heatmap representation, then a conditional generative adversarial network (CGAN) is trained to transform a condition image of pin nets into a connection heatmap, and finally high-confidence anchors are extracted to guide the final CL heuristic construction.

\subsection{Connection Heatmap Representation}
\label{sec:rep}

Inspired by the previous rectilinear Steiner tree representation \cite{du:hubrouter,liu:neuralsteiner}, we define an RSMA-specific connection heatmap using a single-channel grayscale image with pixel values of 0 (background) and 255 (foreground). Specifically, as shown in Fig.~\ref{fig:pipeline}(a), given a pin net and its corresponding RSMA topology, its ground-truth heatmap $\mathcal{H}$ is the combination of the following components:
\begin{itemize}
    \item \textbf{Route Image} ($\mathbf{R}$): A grayscale image where pixels corresponding to the RSMA topology are set to 255, and all other pixels are set to 0.
    \item \textbf{Anchor Image} ($\mathbf{A}$): A grayscale image where pixels corresponding to the routing anchors are set to 255, and all other pixels are set to 0.
    \begin{definition}[Routing Anchor]
        Given a rectilinear Steiner tree, Routing Anchors $\mathcal{A}$ is the union of Topological Vertices $\mathcal{V}$ and Segment Midpoints $\mathcal{C}$, i.e., $\mathcal{A} = \mathcal{V} \cup \mathcal{C}$.
        \begin{itemize}
            \item \textbf{Topological Vertices ($\mathcal{V}$):} Geometric turning points, junctions, and pins.
            \item \textbf{Segment Midpoints ($\mathcal{C}$):} Geometric midpoint of any rectilinear routing segment.
        \end{itemize}
    \end{definition}
    \item \textbf{Mask Image} ($\mathbf{M}$): A grayscale image where pixels in the rows/columns passing through the routing anchors are set to 255, and all other pixels are set to 0. 
\end{itemize}

Conceptually, the route image encompasses the global RSMA topology, the anchor image highlights the most critical points within the topology, and the mask image retains only the valid routing corridors for model training. These images are conceptually distinct yet spatially correlated, collectively forming the connection heatmap.

\begin{figure}[t]
  \centering
  \includegraphics[width=0.6\linewidth]{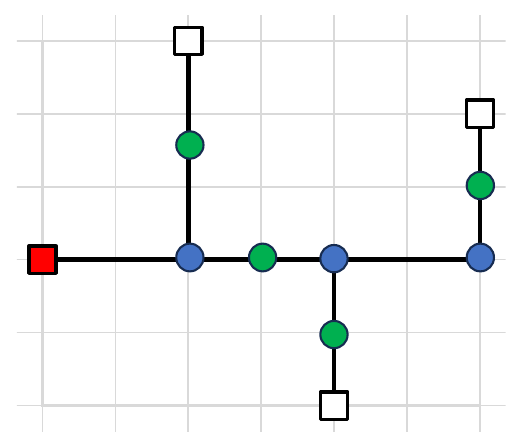}
  \caption{An example of routing anchors (all circles and squares). Red and white squares denote the source and sink pins, respectively. Blue circles represent topological points (turns and junctions). Green circles represent the midpoint of any rectilinear routing segment.}
  \label{fig:routing_anchor}
\end{figure}

In previous work, NeuralSteiner \cite{liu:neuralsteiner} represents the routing structures using topological points (turns and junctions), and HubRouter \cite{du:hubrouter} defines the hub set as the union of topological points and pins. In NeuralSkeleton, the definition of routing anchors explicitly extends these concepts by incorporating segment midpoints, and these routing anchors form the skeleton of the topology. Their differences are illustrated in Fig.~\ref{fig:routing_anchor}. This extension is particularly beneficial for CL-based RSMA construction. As discussed before, the result of CL is highly dependent on the candidate points in the initial queue. Thus, additional critical points provide fine-grained geometric guidance for CL, steering the constructive process more effectively.

\subsection{Connection Heatmap Prediction}
\label{sec:heatmap}
Connection heatmap prediction can be regarded as an image-to-image translation task. As shown in Fig.~\ref{fig:pipeline}(b), the input is a condition image representing the given pin net, while the output is a connection heatmap encoding the probabilistic routing skeleton of the target RSMA topology. The translation is realized using a GAN.\par

\noindent \textbf{Dataset Construction.}
To supervise the GAN, a high-quality expert dataset is constructed. Given the number of pins, a pin net is randomly generated and its RSMA topology is obtained by a state-of-the-art optimal algorithm \cite{wang:pseudo-boolean-rsa}, then both are mapped onto a standardized $64 \times 64$ grid. The ground-truth heatmap $\mathcal{H}$ is synthesized through a weighted linear combination:
\begin{equation}
    \mathcal{H} = \frac{1}{6}(\mathbf{R}' + \mathbf{A}') + \frac{4}{3}\mathbf{M}' - 1,
\end{equation}
where $\mathbf{R}'$ and $ \mathbf{A}'$ are the normalized images of Route $\mathbf{R}$ and Anchor $\mathbf{A}$ (scaled to $[0, 2]$), and $ \mathbf{M}' $ is the normalized Mask $\mathbf{M}$ (scaled to $ \{0, 1\} $). The Mask is assigned a dominant weight to enforce the model's attention on the validity region, while the Route and Anchor provide supervision for learning the underlying topology. Finally, the heatmap $\mathcal{H}$ is further normalized to $[-1, 1]$.

\begin{algorithm}[t]
    \caption{Heatmap-based Routing Skeleton Decoding (HRSD)}
    \label{alg:HRSD}
    \textbf{Input:} $CP$: Set of critical points, $\tilde{\mathcal{H}}$: Connection heatmap \\
    \textbf{Parameter:} $\theta = 0.5$, $L_{max} = 10$ \\
    \textbf{Output:} $\mathcal{A}$: Final set of routing anchors (Initialized as $\emptyset$)
    
    \begin{algorithmic}[1]
        \FOR{$d \in \{x, y\}$}
            \STATE Partition $CP$ into collinear groups $\mathcal{G}$ based on coordinate $d$;
            \FOR{\textbf{each} group $G \in \mathcal{G}$}
                \IF{$|G| < 2$} \STATE \textbf{continue} \ENDIF
                
                \STATE $k \leftarrow (x \text{ if } d = y \text{ else } y)$; \COMMENT{Determine sorting dimension}
                \STATE Sort points in $G$ by coordinate $k$;
                \STATE $p_s, p_e \leftarrow$ First and Last points of $G$;
                \STATE $path \leftarrow \text{GetPathPixels}(p_s, p_e)$; \COMMENT{Inclusive of $p_s$ and $p_e$}
                
                \STATE $W_{total} \leftarrow \sum_{p \in path} \tilde{\mathcal{H}}(p)$; \COMMENT{Sum of heatmap intensities}
                \STATE $W_{mean} \leftarrow W_{total} / |path|$; \COMMENT{Mean pixel intensity}
                
                \IF{$W_{mean} \ge \theta$ \textbf{and} $|G| \le L_{max}$}
                    \STATE $S_{cand} \leftarrow \{p \in path \setminus CP \mid \tilde{\mathcal{H}}(p) > -1\}$; 
                    
                    \IF{$S_{cand} \neq \emptyset$}
                        \STATE $p^* \leftarrow \operatorname*{arg\,max}_{p \in S_{cand}} \tilde{\mathcal{H}}(p)$;
                        \STATE $\mathcal{A} \leftarrow \mathcal{A} \cup \{p^*\}$;
                    \ENDIF
                \ENDIF
            \ENDFOR
        \ENDFOR
        \STATE $\mathcal{A} \leftarrow \mathcal{A} \cup CP$;
        \STATE \textbf{return} $\mathcal{A}$
    \end{algorithmic}
\end{algorithm}

\noindent \textbf{Model Training.}
A conditional GAN \cite{mirza:cgan} is adopted to model the mapping from the pin net condition image to the connection heatmap. The detailed network structures are shown in Fig.~\ref{fig:pipeline}(b). The generator follows a standard encoder-decoder architecture, incorporating residual blocks \cite{he:resnet}, which enables effective feature extraction and spatial reconstruction. The discriminator is designed to distinguish real and generated heatmaps in a conditional manner, outputting a patch-wise score. The GAN is trained using a composite objective that balances pixel-level accuracy and global structural realism. Specifically, the objective includes an MSE-based reconstruction loss ($\mathcal{L}_{\text{rec}}$) to enforce geometric fidelity, a focal loss ($\mathcal{L}_{\text{focal}}$) \cite{lin:focal-loss} to address class imbalance between topology and background, and an adversarial loss ($\mathcal{L}_{\text{GAN}}$):
\begin{equation}
\label{eq:loss}
    \mathcal{L}_{G} = \lambda_{\text{rec}}\mathcal{L}_{\text{rec}} + \lambda_{\text{focal}}\mathcal{L}_{\text{focal}} + \mathcal{L}_{\text{GAN}},
\end{equation}
where the weighting coefficients are empirically determined. The generator and discriminator are optimized alternately following a standard conditional adversarial training process.

\subsection{Routing Anchor Extraction}
\label{sec:decoding}
Although the predicted heatmap $\tilde{\mathcal{H}}$ encodes the probabilistic skeleton of the target topology, it cannot be directly used to guide the CL algorithm. Therefore, an extraction algorithm is proposed to convert the heatmap into a set of routing anchors. As illustrated in Fig.~\ref{fig:pipeline}(c), the process of obtaining the final RSMA topology involves three sequential phases: initial candidate generation (masking and thresholding), heatmap-based routing skeleton decoding (HRSD), and CL routing.

\noindent \textbf{Initial Candidate Generation.}
First, we apply a bounding-box mask derived from the pin locations to suppress noise in invalid routing regions. Then, as the GAN is trained to highlight both topological points and segment midpoints, a simple binary thresholding (0.5) is sufficient to extract an initial set of critical points.

\noindent \textbf{Heatmap-based Routing Skeleton Decoding.}
Although the extracted critical points cover most routing anchors, additional anchors are needed to accurately constrain long routing segments. We propose a heatmap-based routing skeleton decoding method in Algorithm~\ref{alg:HRSD} to address this issue. Specifically, critical points are partitioned into collinear groups along $x$ and $y$ directions (lines 1--8). For each group, we evaluate the pixel-wise average heatmap intensity along the path connecting the endpoints, inclusive of the first and last points (lines 9--12). If the average intensity is at least a predefined threshold ($\theta$) and the number of critical points in the group does not exceed a maximum limit ($L_{max}$), an additional routing anchor is added. The anchor is located at the pixel with the highest heatmap intensity along the path (lines 13--19), and then merged with other critical points to form the final routing anchor set (line 22).

\noindent \textbf{CL Routing.}
The routing anchors serve as the candidate points in the initial queue of the CL algorithm. Leveraging these dense and critical points of the target RSMA topology, the CL algorithm is expected to enable fine-grained construction, thereby generating a high-quality RSMA topology.

\section{Experimental Studies}

In this section, the performance of NeuralSkeleton is evaluated comprehensively on a standard test set with net degrees varying from 5 to 50. We compare our method against a wide range of baselines. Additionally, the zero-shot generalization capability of NeuralSkeleton is rigorously investigated on an extended test set containing larger-scale pin nets with degrees ranging from 51 to 65. Furthermore, we evaluate NeuralSkeleton on the ICCAD15 benchmark \cite{kim:iccad15} to validate its practical applicability in industrial routing scenarios, followed by ablation studies.

\subsection{Experimental Settings}
\label{sec:setting}

\begin{table*}[t]
    \centering
    {\small
    \begin{tabular}{c c *{10}{r}}
        \toprule
        \multirow{2}{*}{Metric} & \multirow{2}{*}{Method} & \multicolumn{10}{c}{Degree} \\
        \cmidrule(lr){3-12}
        & & 5 & 10 & 15 & 20 & 25 & 30 & 35 & 40 & 45 & 50 \\
        \midrule

        \multirow{6}{*}{APE (\%) ($\downarrow$)}
        & Optimal & 0.00 & 0.00 & 0.00 & 0.00 & 0.00 & 0.00 & 0.00 & 0.00 & 0.00 & 0.00 \\
        & CL   & 0.32 & 0.77 & 0.72 & 0.75 & 0.81 & 0.82 & 0.88 & 0.81 & 0.82 & 0.74 \\
        & CHC  & 36.29 & 27.69 & 33.37 & 52.41 & 71.79 & 88.10 & 98.01 & 104.29 & 110.21 & 102.54 \\
        & SALT & 44.39 & 36.87 & 34.31 & 32.10 & 29.80 & 28.83 & 27.94 & 26.27 & 25.75 & 25.37 \\
        & YSD  & 7.27 & 22.62 & 28.06 & 30.76 & 32.77 & 34.19 & 35.50 & 36.29 & 36.73 & 36.89 \\
        & NS   & \textbf{0.24} & \textbf{0.36} & \textbf{0.23} & \textbf{0.26} & \textbf{0.35} & \textbf{0.37} & \textbf{0.42} & \textbf{0.42} & \textbf{0.46} & \textbf{0.41} \\
        \cmidrule(lr){1-12}

        \multirow{6}{*}{\shortstack{Lightness ($\downarrow$)}}
        & Optimal & 1.0078 & 1.0283 & 1.0443 & 1.0578 & 1.0664 & 1.0720 & 1.0745 & 1.0912 & 1.0944 & 1.0984 \\
        & CL   & 1.0111 & 1.0362 & 1.0518 & 1.0658 & 1.0752 & 1.0809 & 1.0841 & 1.1002 & 1.1034 & 1.1065 \\
        & CHC  & 1.3736 & 1.3128 & 1.3927 & 1.6123 & 1.8320 & 2.0168 & 2.1275 & 2.2283 & 2.3005 & 2.2248 \\
        & SALT & 1.4553 & 1.4075 & 1.4027 & 1.3974 & 1.3860 & 1.3809 & 1.3749 & 1.3774 & 1.3765 & 1.3773 \\
        & YSD  & 1.0812 & 1.2609 & 1.3373 & 1.3830 & 1.4154 & 1.4390 & 1.4562 & 1.4874 & 1.4966 & 1.5034 \\
        & NS   & \textbf{1.0102} & \textbf{1.0320} & \textbf{1.0467} & \textbf{1.0606} & \textbf{1.0701} & \textbf{1.0760} & \textbf{1.0790} & \textbf{1.0958} & \textbf{1.0994} & \textbf{1.1029} \\
        \cmidrule(lr){1-12}

        \multirow{6}{*}{Average Time (s) ($\downarrow$)}
        & Optimal & 0.02 & 0.05 & 4.71 & 16.18 & 4.46 & 2.41 & 2.79 & 4.59 & 8.30 & 13.91 \\
        & CL   & 0.13 & 0.13 & 0.13 & 0.13 & 0.14 & 0.13 & 0.13 & 0.13 & 0.13 & 0.13 \\
        & CHC  & 0.75 & 1.10 & 1.83 & 2.98 & 4.46 & 6.09 & 8.52 & 11.71 & 14.69 & 17.62 \\
        & SALT & 0.03 & 0.03 & 0.03 & 0.03 & 0.04 & 0.04 & 0.04 & 0.04 & 0.04 & 0.04 \\
        & YSD  & 0.05 & 0.17 & 0.32 & 0.48 & 0.26 & 0.07 & 0.08 & 0.10 & 0.11 & 0.11 \\
        & NS   & 0.15 & 0.15 & 0.13 & 0.13 & 0.14 & 0.14 & 0.13 & 0.15 & 0.15 & 0.15 \\
        \bottomrule
    \end{tabular}
    }
    \caption{Experimental Results on Standard Test Set. ($\downarrow$) indicates that lower values are better. The best results (excluding Optimal) are highlighted in bold.}
    \label{tab:comprehensive_results_metric_style}
\end{table*}

\begin{table*}[t]
    \centering
    {\small
    \begin{tabular}{c c *{10}{r}}
        \toprule
        \multirow{2}{*}{Metric} & \multirow{2}{*}{Method} & \multicolumn{10}{c}{Degree} \\
        \cmidrule(lr){3-12}
        & & 5 & 10 & 15 & 20 & 25 & 30 & 35 & 40 & 45 & 50 \\
        \midrule

        \multirow{5}{*}{Gap to CL (\%) ($\downarrow$)}
        & CL   & 0.00 & 0.00  & 0.00  & 0.00  & 0.00  & 0.00  & 0.00  & 0.00  & 0.00  & 0.00   \\
        & SALT & 0.80 & 14.45 & 19.27 & 27.97 & 27.70 & 31.63 & 37.72 & 36.88 & 27.35 & 6.95   \\
        & CHC  & 87.24 & 77.02 & 71.87 & 66.98 & 74.17 & 88.47 & 98.53 & 107.24 & 73.09 & 81.29 \\
        & YSD  & 4.09 & 16.56 & 21.24 & 24.54 & 25.12 & 25.75 & 26.09 & 26.76 & 26.00 & 32.81 \\
        & NS   & \textbf{-0.01} & \textbf{-0.20} & \textbf{-0.50} & \textbf{-0.95} & \textbf{-1.20} & \textbf{-1.11} & \textbf{-1.01} & \textbf{-0.95} & \textbf{-1.79} & \textbf{-1.24} \\
        \cmidrule(lr){1-12}

        \multirow{5}*{\shortstack{Lightness ($\downarrow$)}}
        & CL   & 1.0828  & 1.0983  & 1.1241  & 1.1469  & 1.2186 & 1.1655 & 1.1655 & 1.2172 & 1.1768 & 1.1737 \\
        & SALT & 1.0915  & 1.2570  & 1.3408  & 1.4677 & 1.5560 & 1.5342 & 1.6051 & 1.6662 & 1.4986 & 1.2552 \\
        & CHC  & 2.0274  & 1.9442 & 1.9322 & 1.9152 & 2.1223 & 2.1966 & 2.3139 & 2.5227 & 2.0369 & 2.1278 \\
        & YSD  & 1.1271  & 1.2802  & 1.3629  & 1.4284 & 1.5247 & 1.4657 & 1.4696 & 1.5430 & 1.4828 & 1.2807 \\
        & NS   & \textbf{1.0825}  & \textbf{1.0960}  & \textbf{1.1184}  & \textbf{1.1360}  & \textbf{1.2038} & \textbf{1.1525} & \textbf{1.1536} & \textbf{1.2057} & \textbf{1.1556} & \textbf{1.1591} \\
        
        \bottomrule
    \end{tabular}
    }
    \caption{Experimental Results on ICCAD15 Dataset. ($\downarrow$) indicates that lower values are better. Best results are in bold.}
    \label{tab:iccad15_results}
\end{table*}

\noindent \textbf{Dataset Details.}
For model training, we generated 5,000 pin net instances per degree ranging from 4 to 50. It should be noted that the degree of a pin net refers to the number of sink pins (excluding the source) \cite{wang:pseudo-boolean-rsa}. For each instance, the source pin was fixed at the origin $(0, 0)$, while the sink pins were uniformly distributed within the range $(-100, 100)$. Subsequently, all pins were mapped onto a $64 \times 64$ grid image. Correspondingly, the ground-truth RSMA topology was obtained using the optimal algorithm \cite{wang:pseudo-boolean-rsa}. Consistent with the previous setting \cite{wang:pseudo-boolean-rsa}, any instance exceeding a 5-minute solving time was regarded as a failure and excluded from the dataset. As a result, out of the initial 235,000 generated instances, only 150,650 were successfully solved and retained (an overall success rate of 64.1\%). The success rate of the exact solver drops significantly for large-scale instances, which highlights the scalability bottleneck of exact algorithms and motivates our learning-based heuristic approach. We used 50 threads to accelerate the solving process of the exact solver. Furthermore, to prevent data leakage, the retained instances were first randomly split into training (70\%) and validation (30\%) sets, and each split was then augmented by rotating the grid images by $90^\circ$ and $180^\circ$, resulting in a final dataset of 451,950 instances.

For model evaluation, we constructed three distinct test sets in a similar manner to ensure a comprehensive verification. Specifically, the evaluation begins with a synthetic standard test set comprising a total of 66,310 instances with degrees ranging from 5 to 50 in increments of 5. To further evaluate the out-of-distribution generalization capability of the model, a synthetic extended test set is incorporated, which contains a total of 3,584 larger-scale instances with degrees ranging from 51 to 65 in increments of 1. Crucially, to validate the practical applicability of NeuralSkeleton in industrial routing scenarios, we also establish an ICCAD15 benchmark test set by extracting real-world circuit nets from the ICCAD 2015 CAD Contest routing benchmarks, covering net degrees from 5 to 50.

\noindent \textbf{Implementation Details. }
In the loss function (Eq.~\ref{eq:loss}), the weighting coefficients were empirically set to $\lambda_{\text{rec}} = \lambda_{\text{focal}} = 5 \times 10^{4}$, to ensure a strong reconstruction supervision. In model training, Adam optimizer \cite{kingma:adam} was employed, with a batch size of 256, an initial learning rate of $2 \times 10^{-4}$, and a decay factor of 0.96 every 10 epochs. In the HRSD algorithm, the threshold $\theta$ was set to 0.5, and the maximum limit $L_{max}$ was set to 10. NeuralSkeleton and all the baselines run on a workstation equipped with dual AMD EPYC 9654 96-Core CPUs and six NVIDIA RTX 6000 Ada Generation GPUs.

\subsection{Effectiveness Study}
\label{sec:comparison}
Following the previous work \cite{liu:rest,du:hubrouter}, the average percentage error (APE=$(WL - WL_{opt}) / WL_{opt}$) is used to evaluate the effectiveness of different RSMA algorithms, where $WL$ and $WL_{opt}$ represent the total wirelength of the obtained RSMA and the optimal RSMA, respectively. For the ICCAD15 dataset where optimal solutions are unavailable, we report the gap to CL as the reference baseline. Additionally, the Lightness metric ($WL / WL_{FLUTE}$) \cite{chen:salt} is introduced to evaluate the wirelength ratio compared to the RSMT obtained by FLUTE \cite{chu:flute}.

\noindent \textbf{Comparison on the Standard Test Set.}
Table~\ref{tab:comprehensive_results_metric_style} summarizes the results of NeuralSkeleton (NS) against the optimal algorithm \cite{wang:pseudo-boolean-rsa}, classical heuristics (CL \cite{cordova:heuristic-rsa}, SALT \cite{chen:salt}, CHC \cite{julstrom:chc}), and the RL framework YSD \cite{yang:towards-timing-driven}. To enable fair evaluation on larger nets, we carefully re-implemented YSD's omitted decomposition module. NS consistently outperforms all baselines in wirelength and maintains the lowest Lightness ratio. While YSD yields APEs up to 37\% and Lightness scores exceeding 1.5 on larger instances, NS maintains robust, near-optimal performance. Regarding runtime, since modern VLSI designs contain millions of nets, solving efficiency is crucial. Traditional methods face severe trade-offs: SALT is fast but incurs massive wirelength penalties, whereas CHC exhibits exponential runtime growth. Notably, while the exact solver relies on 50 threads for acceleration, NS and CL operate strictly on a single thread (though both inherently support batch processing). Despite this hardware disadvantage, NS demonstrates exceptional scalability. Although the generative pre-processing makes NS slightly slower than pure CL, its runtime remains remarkably stable across all scales, making it well-suited for large-scale VLSI routing.

\noindent \textbf{Comparison on Real-World Benchmarks.}
To further validate the effectiveness of our method, we evaluate the performance on the real-world ICCAD15 dataset, as shown in Table~\ref{tab:iccad15_results}. We report the gap to CL as the reference baseline. Notably, as the net degree increases, NS not only scales flawlessly but surpasses the highly optimized CL baseline, achieving a negative gap and lower Lightness. This demonstrates that the routing anchors predicted by the generative model effectively guide the heuristic refinement process to escape local optima, even on real-world pin distributions. By contrast, other baselines struggle significantly, with the optimality gap for CHC exceeding 100\% at higher degrees, and YSD plateauing with gaps over 25\% alongside substantial Lightness penalties. This discrepancy highlights a fundamental limitation of pure RL paradigms: they inherently struggle to guarantee complex, hard geometric constraints, such as the strict shortest-path requirement of RSMA. These results strongly demonstrate that NeuralSkeleton, by deeply integrating a generative model with a heuristic solver, is a highly effective and promising paradigm for large-scale RSMA construction in industrial routing scenarios.

\begin{figure}[t]
    \centering
    \includegraphics[width=1\linewidth]{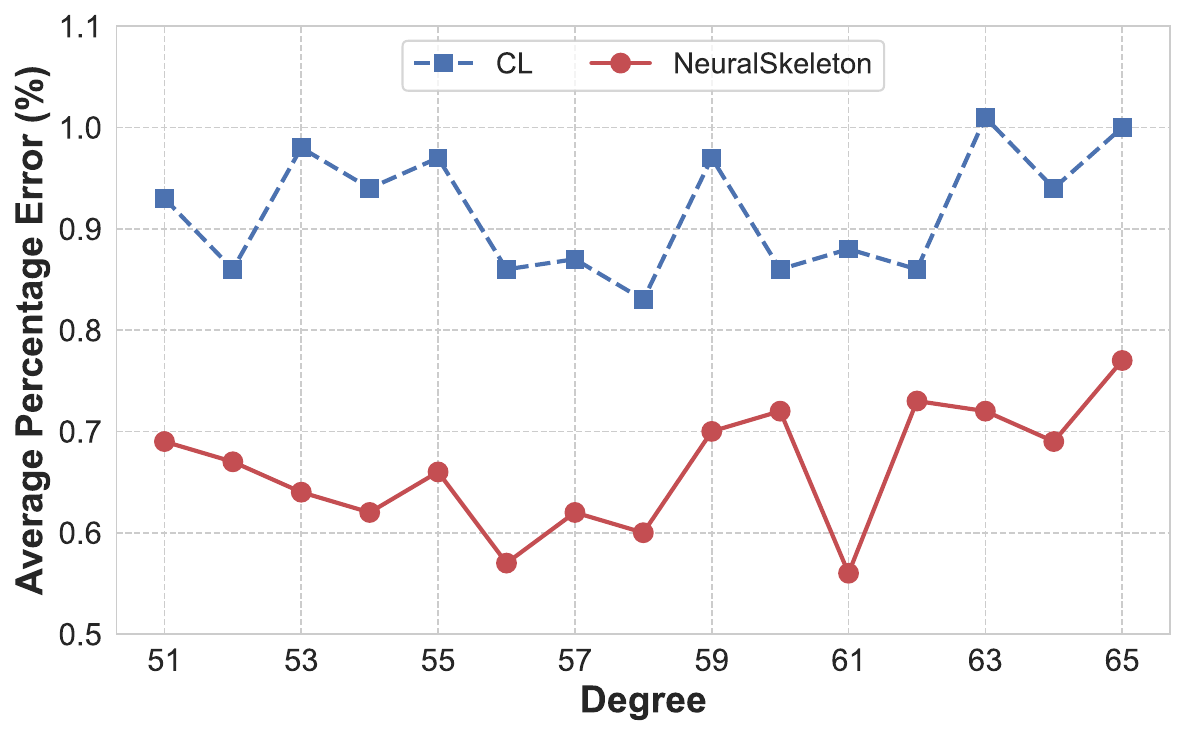}
    \caption{Generalization study.}
    \label{fig:extended_result}
\end{figure}

\subsection{Generalization Study}
\label{sec:generalization}
\begin{figure}[t]
  \centering
  \includegraphics[width=0.48\linewidth]{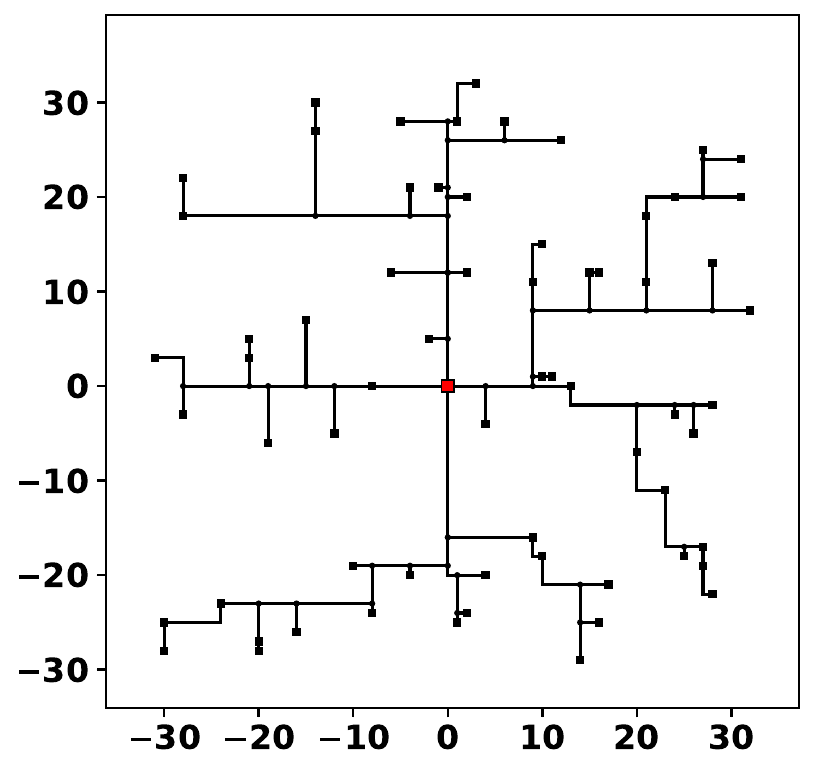}\hfill
  \includegraphics[width=0.48\linewidth]{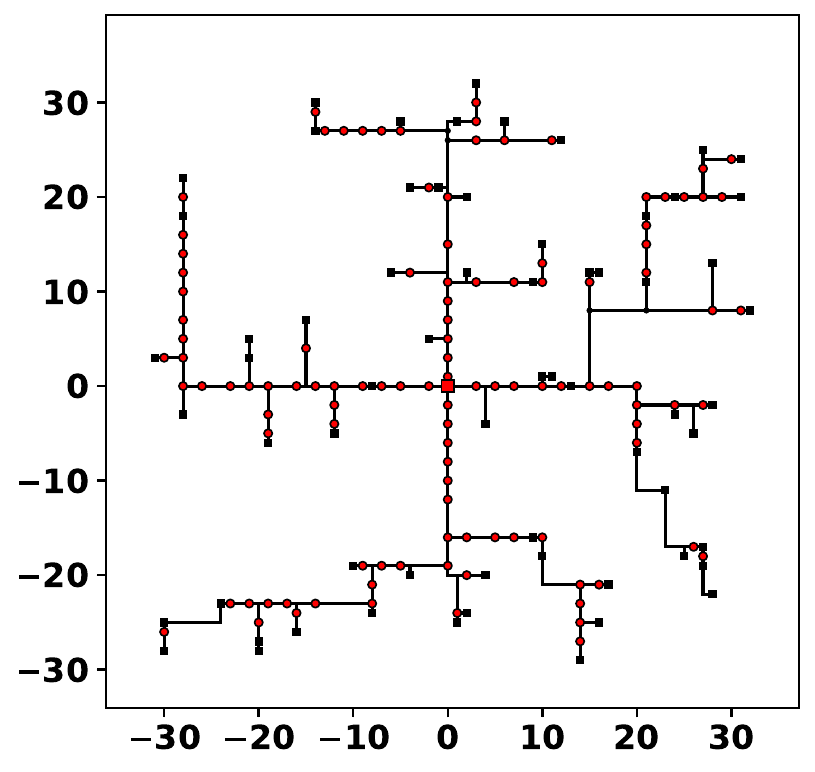}
  \caption{RSMA visualization for a 65-degree pin net. The CL algorithm (left) and NeuralSkeleton (right) obtain total wirelengths of 436 and 423, respectively.}
  \label{fig:gen_vis}
\end{figure}

Moreover, an extended test set with increased net degrees (51 to 65) was constructed. The results on these unseen instances of NeuralSkeleton and the CL algorithm \cite{cordova:heuristic-rsa} are shown in Fig. \ref{fig:extended_result}. It is obvious that the APE curve of NS is stable and much lower than that of CL. This confirms that the well-trained generative model learns the underlying topological rules of RSMA, not merely overfitting to specific patterns. The visualizations of two RSMA topologies for a 65-degree pin net are shown in Fig. \ref{fig:gen_vis}. 

\begin{figure}[t]
    \centering
    \includegraphics[width=1\linewidth]{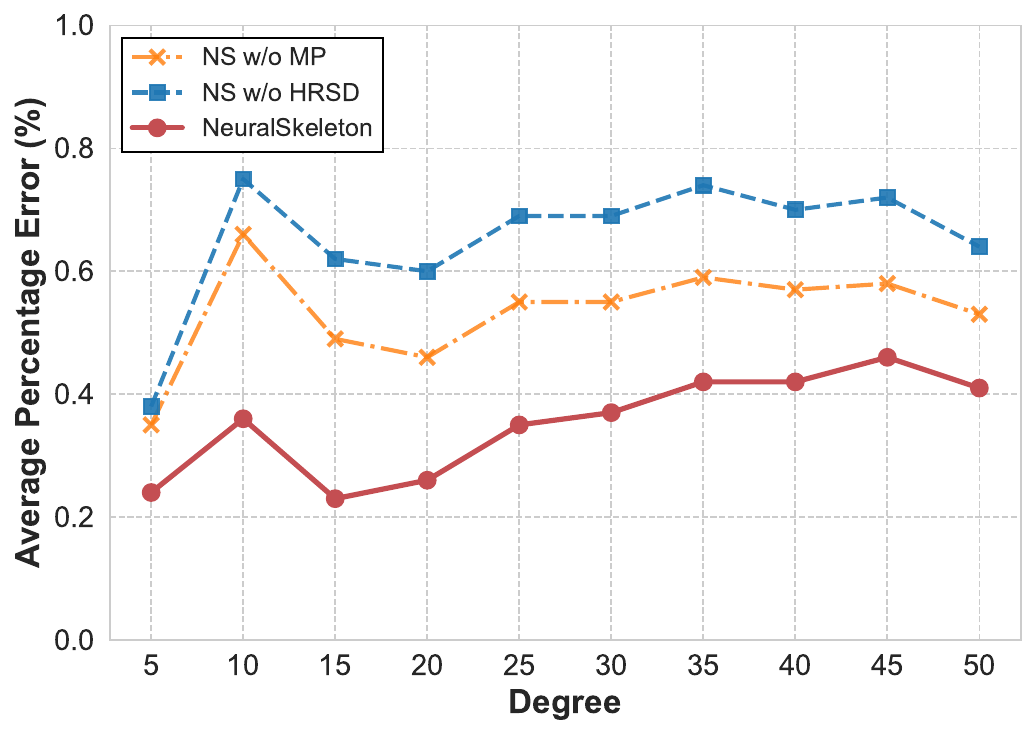}
    \caption{Ablation study on key components.}
    \label{fig:ablation_rep}
\end{figure}

\subsection{Ablation Study}
\label{sec:ablation}

Two key contributions of NeuralSkeleton are the introduction of segment midpoints in the routing anchor representation and HRSD. To validate their effectiveness, we compare the results of NeuralSkeleton on the standard test set against variants without midpoints (marked as NS w/o MP) and without HRSD (marked as NS w/o HRSD), as shown in Fig.~\ref{fig:ablation_rep}. Removing segment midpoints consistently increases the APE across all degrees, confirming that additional critical points along long segments provide finer-grained guidance for the CL heuristic. Removing HRSD leads to an even larger degradation, with the APE rising up to 0.75\% at degree 10 and 0.74\% at degree 35. This demonstrates that collinear path verification and peak anchor recovery in HRSD are crucial for filtering noisy heatmap predictions and maintaining high topological accuracy across all degrees.

\begin{figure}[t]
    \centering
    \includegraphics[width=1\linewidth]{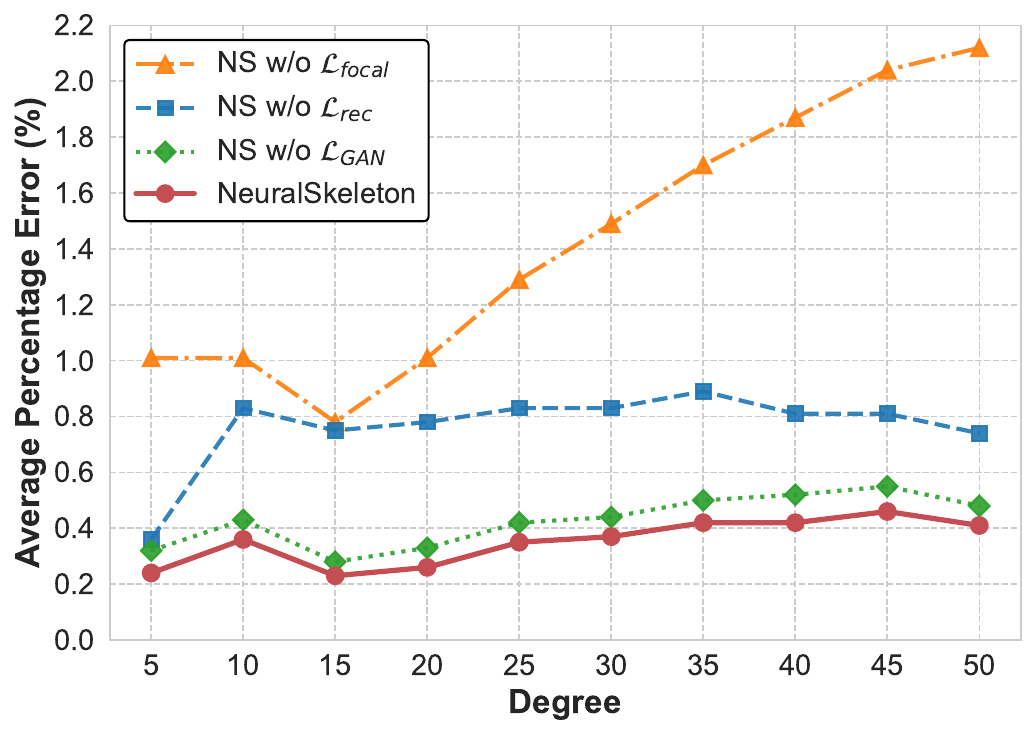}
    \caption{Ablation study on loss function.}
    \label{fig:ablation_loss}
\end{figure}

Moreover, we conduct an ablation study on the loss terms ($\mathcal{L}_{\text{focal}}$, $\mathcal{L}_{\text{rec}}$, and $\mathcal{L}_{\text{GAN}}$) in Eq.~\ref{eq:loss}. As shown in Fig.~\ref{fig:ablation_loss}, removing $\mathcal{L}_{\text{focal}}$ causes the APE to increase sharply with degree, reaching 2.12\% at degree 50 (over $5\times$ higher than NeuralSkeleton's 0.41\%), which highlights its critical role in addressing severe class imbalance to capture sparse topological structures. Removing $\mathcal{L}_{\text{rec}}$ noticeably degrades performance, keeping the APE between 0.74\% and 0.89\% for degrees 10 to 50, demonstrating that pixel-wise reconstruction is essential for enforcing geometric fidelity and spatial alignment. Finally, removing $\mathcal{L}_{\text{GAN}}$ results in a small but consistent APE increase of 0.05\% to 0.10\% across all degrees, verifying that adversarial supervision refines the global structural coherence of the generated heatmaps and suppresses fragmented predictions in complex routing regions.

\section{Conclusion}

By analyzing the limitation of the well-known heuristic RSMA algorithm (i.e., CL \cite{cordova:heuristic-rsa}), this paper proposes an enhanced RSMA algorithm based on a generative model. Specifically, the heatmap representation not only considers traditional topological points (turns and junctions \cite{du:hubrouter,liu:neuralsteiner}) but also incorporates midpoints of segments, thus these routing anchors provide a more comprehensive representation of the topological skeleton. By leveraging the proposed routing anchor representation and a heatmap-based routing skeleton decoding algorithm, our NeuralSkeleton approach establishes a new ``predict-then-refine'' paradigm for the RSMA problem with hard constraints. Extensive experiments show that the predicted routing anchors can effectively guide the CL heuristic, enabling fine-grained construction and yielding significantly improved RSMA topologies. In the future, we will explore end-to-end learning-based frameworks for complex Steiner tree problems (such as RSMA).

\section{Acknowledgments}
This work was supported by the National Natural Science Foundation of China (NSFC) under Grant No. 62476119, No. 92473113, and No. 92682124.

\bibliography{NeuralSkeleton}

\clearpage
\appendix
\twocolumn[
\begin{center}
    {\Large \bfseries Supplementary Material \par}
    \vspace{1.0em}
\end{center}
]

\section{Dataset Construction Details}
To train and evaluate NeuralSkeleton comprehensively, we construct large-scale synthetic test sets using a state-of-the-art exact RSMA solver \cite{wang:pseudo-boolean-rsa} and a real-world industrial test set from the ICCAD15 benchmark \cite{kim:iccad15}.

\begin{figure}[t]
    \centering
    \begin{subfigure}{0.95\linewidth}
        \centering
        \includegraphics[width=\linewidth]{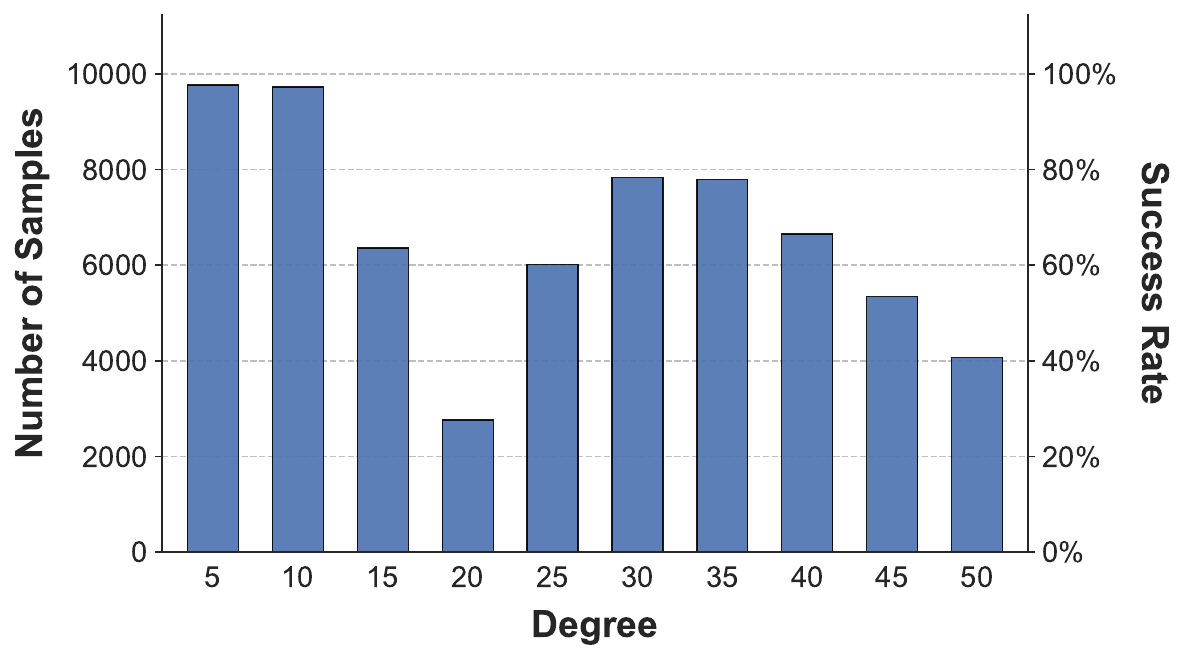}
        \caption{Standard Test Set.}
        \label{fig:standard_test}
    \end{subfigure}

    \vspace{0.5em}

    \begin{subfigure}{0.95\linewidth}
        \centering
        \includegraphics[width=\linewidth]{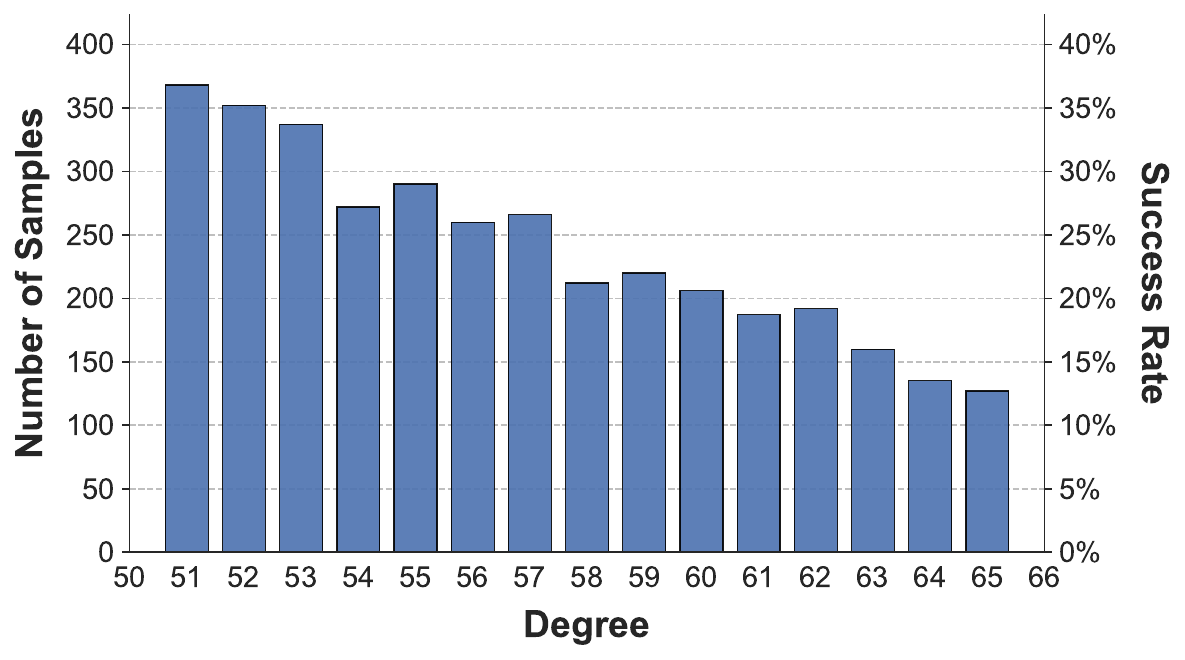}
        \caption{Extended Test Set.}
        \label{fig:extended_test}
    \end{subfigure}
    \caption{Sample counts and exact-solver success rates across net degrees on the constructed (a) Standard Test Set (10,000 generated instances per degree) and (b) Extended Test Set (1,000 generated instances per degree).}
    \label{fig:test_distributions}
\end{figure}

\noindent \textbf{Synthetic Test Sets.}
Using the same generation protocol and 5-minute timeout threshold as in the main paper, we construct two synthetic test sets whose sample counts and exact-solver success rates are shown in Fig.~\ref{fig:test_distributions}. For the \textit{Standard Test Set} (Fig.~\ref{fig:standard_test}), 10,000 instances are generated per degree from 5 to 50 (in increments of 5), yielding 66,310 solved instances in total. For the \textit{Extended Test Set} (Fig.~\ref{fig:extended_test}), 1,000 instances are generated per degree from 51 to 65 (in increments of 1), yielding 3,584 solved instances.

\noindent \textbf{Real-World Benchmark (ICCAD15).}
To validate industrial applicability, we extract real-world circuit nets from the ICCAD15 benchmark \cite{kim:iccad15} covering net degrees from 5 to 50 and group them by degree: if a degree has more than 10,000 instances, we randomly sample 10,000; otherwise, all available instances are retained.

\section{Evaluation on Exact-Solver Timeout Instances}
As described in the Experimental Settings of the main paper, instances exceeding the 5-minute time limit of the exact solver are excluded from training and standard evaluation. A natural question is whether training exclusively on exact-solver-solvable instances introduces selection bias that degrades performance on these harder, unsolved instances.

\begin{figure}[t]
    \centering
    \includegraphics[width=0.95\linewidth]{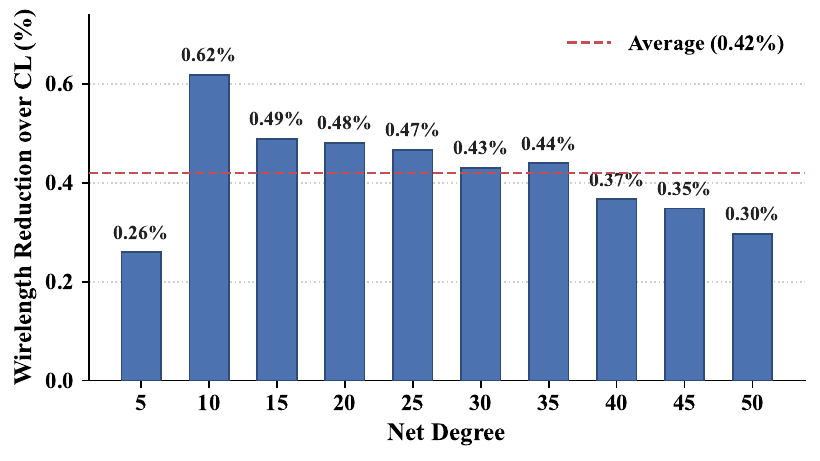}
    \caption{Relative wirelength reduction of NeuralSkeleton over CL on exact-solver timeout instances across different net degrees.}
    \label{fig:timeout_improvement}
\end{figure}

To investigate this, we evaluate NeuralSkeleton (NS) against the CL heuristic on the exact-solver timeout instances across degrees 5 to 50. Since optimal solutions are unavailable for these instances, Fig.~\ref{fig:timeout_improvement} reports the relative wirelength reduction achieved by NS over CL. NS consistently outperforms CL across all ten degrees, achieving an average relative wirelength reduction of 0.42\% (ranging from 0.26\% to 0.62\%). These results confirm that NeuralSkeleton generalizes effectively beyond exact-solver-solvable instances without suffering from selection bias, while maintaining fast and stable inference where exact solvers fail to terminate.

\section{Oracle Analysis with Ground-Truth Guidance}
To examine the empirical upper bound of our ``predict-then-refine'' paradigm and decouple generation error from decoding/refinement error, we conduct an oracle experiment (\textbf{GT+CL}) on the standard test set by feeding ground-truth routing skeletons directly into the refinement stage. Table~\ref{tab:oracle_results} compares the average wirelength and APE of GT+CL against the exact optimal solutions and NeuralSkeleton (NS).

Two key observations emerge from Table~\ref{tab:oracle_results}. First, even with ground-truth guidance, GT+CL exhibits a small residual APE of 0.20\% on average (0.01\%--0.26\% across degrees), stemming from $64 \times 64$ grid coordinate quantization and the greedy polar-order merging of CL. Second, NS achieves an average APE of 0.35\%, within only 0.15\% of GT+CL—and nearly matches the oracle at degrees 15 (0.23\% vs.\ 0.21\%) and 20 (0.26\% vs.\ 0.25\%). Relative to pure CL (average APE of 0.74\%), NS captures over 72\% of the wirelength reduction achievable by oracle guidance, confirming both the high fidelity of our CGAN-based skeleton prediction and the potential of end-to-end learning frameworks to close the remaining heuristic gap.

\section{Hyperparameter Analysis of HRSD}
\begin{figure}[t!]
    \centering
    \begin{subfigure}{0.84\linewidth}
        \centering
        \includegraphics[width=\linewidth]{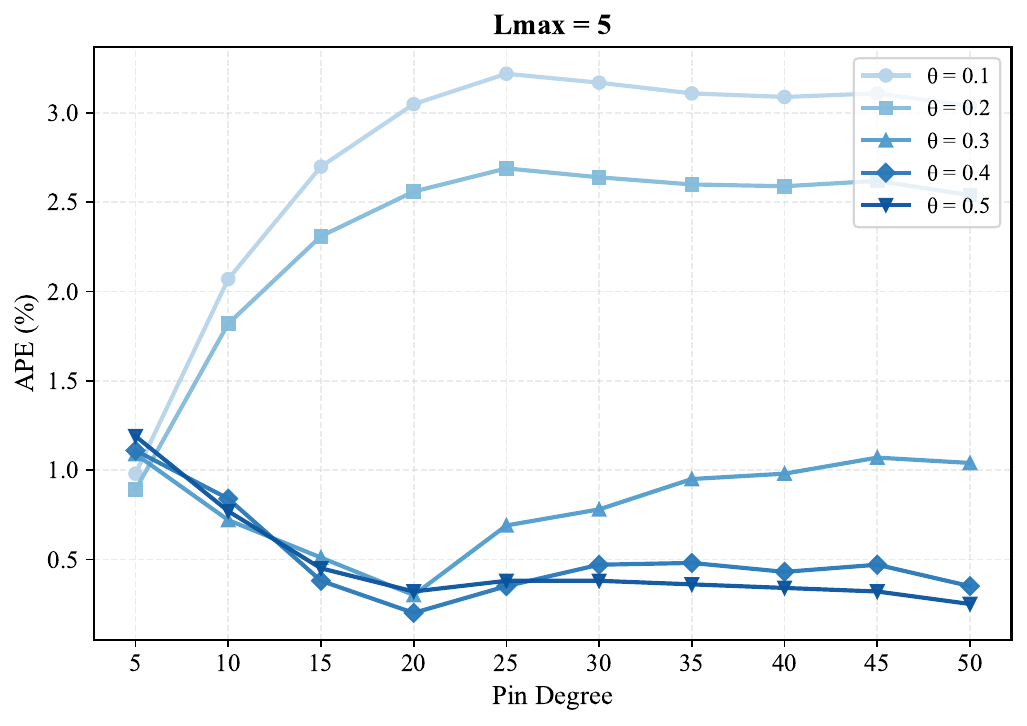}
        \caption{$L_{\text{max}} = 5$}
        \label{fig:hrsd_lmax5}
    \end{subfigure}

    \vspace{0.3em}

    \begin{subfigure}{0.84\linewidth}
        \centering
        \includegraphics[width=\linewidth]{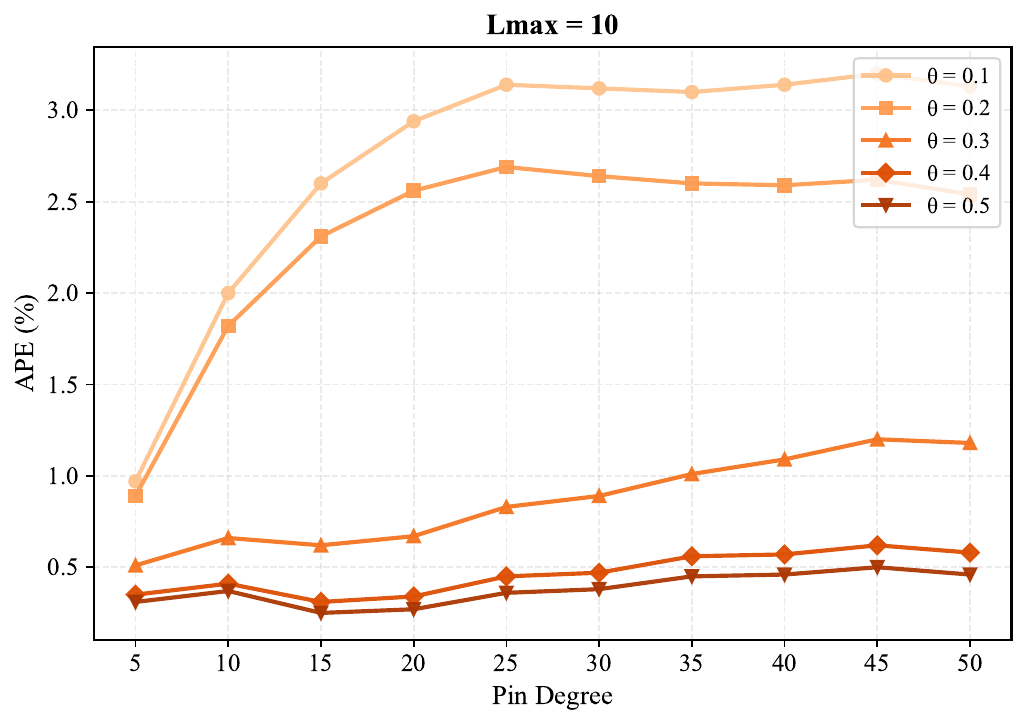}
        \caption{$L_{\text{max}} = 10$}
        \label{fig:hrsd_lmax10}
    \end{subfigure}

    \vspace{0.3em}

    \begin{subfigure}{0.84\linewidth}
        \centering
        \includegraphics[width=\linewidth]{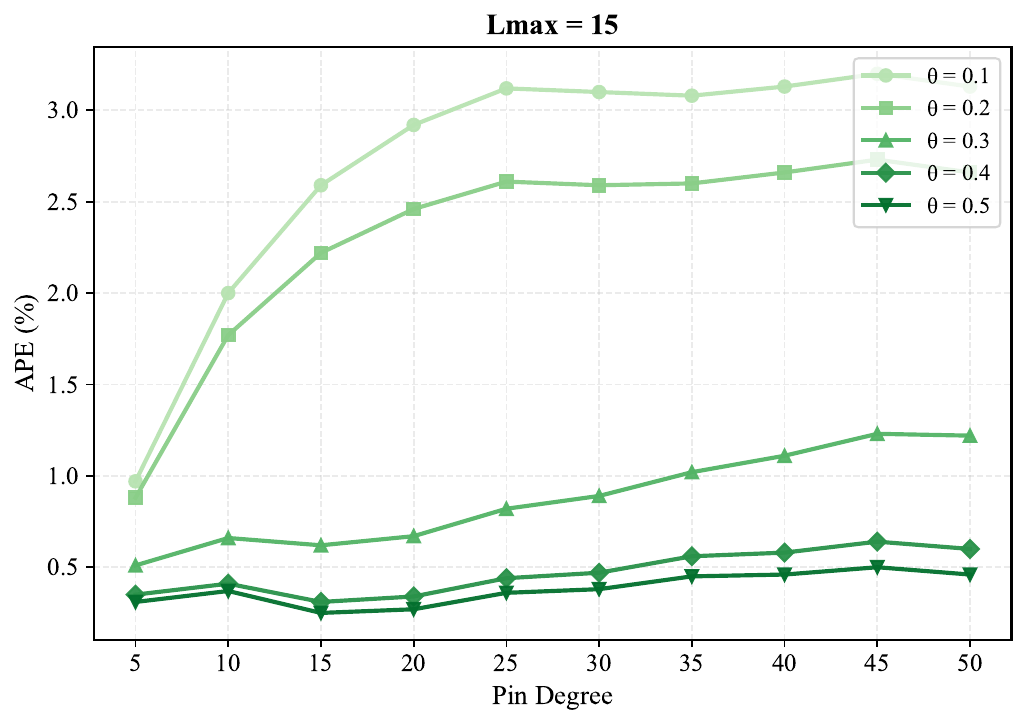}
        \caption{$L_{\text{max}} = 15$}
        \label{fig:hrsd_lmax15}
    \end{subfigure}
    \caption{APE performance of HRSD under different intensity thresholds $\theta$ and maximum collinear group capacities $L_{\text{max}}$ on the standard test set.}
    \label{fig:hrsd_ablation}
\end{figure}

In the Heatmap-based Routing Skeleton Decoding (HRSD) algorithm (Algorithm~\ref{alg:HRSD}), two hyperparameters govern the quality and density of extracted routing anchors: the intensity threshold $\theta$ and the maximum collinear group capacity $L_{\text{max}}$. While the default values ($\theta = 0.5$ and $L_{\text{max}} = 10$) are determined on the validation set, we further conduct a post-hoc sensitivity analysis on the standard test set across all net degrees with $\theta \in [0.1, 0.5]$ and $L_{\text{max}} \in \{5, 10, 15\}$ to evaluate their effects on RSMA wirelength and verify the robustness of our choices (Fig.~\ref{fig:hrsd_ablation}).

\noindent \textbf{Impact of Intensity Threshold $\theta$.}
The threshold $\theta$ sets the minimum average heatmap intensity along a collinear path required for additional anchor insertion. Across all three $L_{\text{max}}$ settings, $\theta = 0.1$ is overly permissive, allowing low-confidence background regions to introduce noisy anchors that perturb CL's greedy merging and yield the highest APE across all degrees. As $\theta$ increases from 0.1 to 0.5, false-positive anchors are progressively filtered out and APE decreases monotonically, with the largest gain occurring between $\theta = 0.1$ and $\theta = 0.3$. Performance saturates at $\theta = 0.5$; larger thresholds yield no further wirelength reduction, whereas excessively high values (e.g., $\theta = 0.9$) discard valid structural anchors. We thus report the sensitive interval $[0.1, 0.5]$ for clarity.

\begin{table}[t]
    \centering
    {\small
    \begin{tabular}{r r r r r}
        \toprule
        \multirow{2}{*}{Degree} & \multicolumn{2}{c}{Avg. Wirelength} & \multicolumn{2}{c}{APE (\%) ($\downarrow$)} \\
        \cmidrule(lr){2-3} \cmidrule(lr){4-5}
        & Optimal & GT+CL & GT+CL & NS \\
        \midrule
        5  & 100.84 & 100.86 & 0.01 & 0.24 \\
        10 & 155.51 & 155.68 & 0.10 & 0.36 \\
        15 & 194.39 & 194.80 & 0.21 & 0.23 \\
        20 & 229.02 & 229.59 & 0.25 & 0.26 \\
        25 & 261.90 & 262.58 & 0.26 & 0.35 \\
        30 & 288.66 & 289.37 & 0.25 & 0.37 \\
        35 & 312.74 & 313.50 & 0.24 & 0.42 \\
        40 & 334.72 & 335.50 & 0.23 & 0.42 \\
        45 & 355.15 & 355.95 & 0.23 & 0.46 \\
        50 & 374.43 & 375.25 & 0.22 & 0.41 \\
        \midrule
        Avg. & -- & -- & 0.20 & 0.35 \\
        \bottomrule
    \end{tabular}
    }
    \caption{Oracle analysis on the standard test set comparing ground-truth-guided CL (GT+CL) with Optimal and NeuralSkeleton (NS). ($\downarrow$) indicates that lower values are better.}
    \label{tab:oracle_results}
\end{table}

\noindent \textbf{Impact of Maximum Group Capacity $L_{\text{max}}$.}
The parameter $L_{\text{max}}$ bounds the maximum number of critical points processed in a collinear group, controlling anchor granularity along long segments. At $L_{\text{max}} = 5$, long collinear corridors lack intermediate anchor guidance, causing CL to fall back to coarse-grained merging, especially on high-degree nets. Increasing $L_{\text{max}}$ from 5 to 10 substantially lowers APE across all degrees, whereas increasing it to 15 yields nearly overlapping curves with extra path-intensity evaluation overhead. Overall, these post-hoc results confirm that our validation-selected default settings ($\theta = 0.5$ and $L_{\text{max}} = 10$) achieve a favorable balance between solution quality and runtime.

\section{Visualization of Training Progress}
\begin{figure*}[tp]
    \centering
    \begin{subfigure}{\textwidth}
        \centering
        \includegraphics[width=\linewidth]{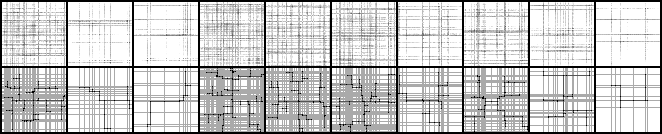}
        \caption{Epoch 0}
        \label{fig:ep0_train}
    \end{subfigure}

    \vspace{0.3em}

    \begin{subfigure}{\textwidth}
        \centering
        \includegraphics[width=\linewidth]{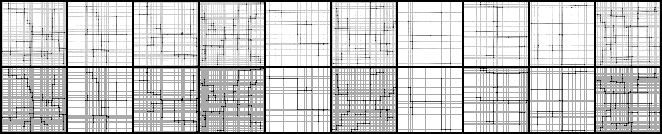}
        \caption{Epoch 20}
        \label{fig:ep20_train}
    \end{subfigure}

    \vspace{0.3em}

    \begin{subfigure}{\textwidth}
        \centering
        \includegraphics[width=\linewidth]{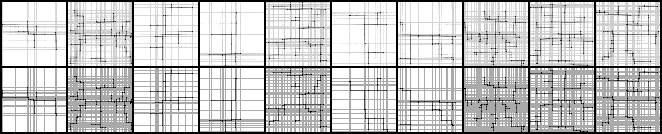}
        \caption{Epoch 40}
        \label{fig:ep40_train}
    \end{subfigure}

    \vspace{0.3em}

    \begin{subfigure}{\textwidth}
        \centering
        \includegraphics[width=\linewidth]{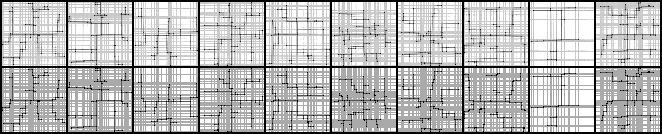}
        \caption{Epoch 60}
        \label{fig:ep60_train}
    \end{subfigure}

    \vspace{0.3em}

    \begin{subfigure}{\textwidth}
        \centering
        \includegraphics[width=\linewidth]{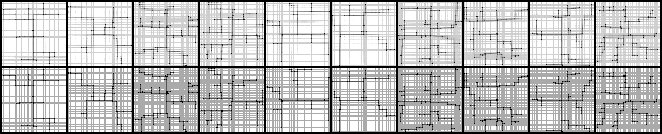}
        \caption{Epoch 80}
        \label{fig:ep80_train}
    \end{subfigure}
    \caption{Visualization of predicted connection heatmaps (top row) and ground-truth heatmaps (bottom row) at different training epochs on the training set.}
    \label{fig:train_progress}
\end{figure*}

To illustrate the learning dynamics of NeuralSkeleton, Fig.~\ref{fig:train_progress} presents the predicted connection heatmaps (top row) alongside the corresponding ground-truth heatmaps (bottom row) at Epochs 0, 20, 40, 60, and 80 on the training set.

\end{document}